\documentclass[lettersize,journal]{IEEEtran}
\usepackage{amsmath,amsfonts}
\usepackage{algorithmic}
\usepackage{algorithm}
\usepackage{array}
\usepackage[caption=false,font=normalsize,labelfont=sf,textfont=sf]{subfig}
\usepackage{textcomp}
\usepackage{float}
\usepackage{stfloats}
\usepackage{url}
\usepackage{verbatim}
\usepackage{graphicx}
\usepackage[outdir=./figure/]{epstopdf}
\usepackage[caption=false,font=normalsize,labelfont=sf,textfont=sf]{subfig}
\usepackage{cite}
\usepackage{multirow}
\usepackage{romannum}
\usepackage{amsthm}
\usepackage{amssymb}
\theoremstyle{definition}
\newtheorem{definition}{Definition}
\DeclareMathOperator*{\argmin}{arg\,min}
\usepackage[newcommands]{ragged2e}
\newcommand{\etal}{\textit{et al.}}

\begin{document}

\pagenumbering{arabic}

\title{ Conscious Frontier Analysis Model: Learning-Based Path Planning for PointGoal Navigation}

\author{Shri Harish Manoharan\thanks{Shri Harish Manoharan and Chao-Tsung Huang are with the Department of Electrical Engineering,  National Tsing Hua University, Taiwan.}%
, Wei-Yu Chiu,\thanks{Wei-Yu Chiu is with the School of Information and Technology,  Deakin University, Australia (e-mail: chiuweiyu@gmail.com).}
and Chao-Tsung Huang %
\thanks{This paper has supplementary downloadable material available at http://ieeexplore.ieee.org, provided by the authors.  This includes a multimedia MP4 video clip demonstrating the results of this research in both simulation and real-world environments.}
\thanks{\copyright\ 2025 IEEE. All rights reserved, including rights for text and data mining, and training of artificial intelligence and
similar technologies. Personal use is permitted, but republication/redistribution requires IEEE permission.}
}%

\maketitle

\begin{abstract}
The objective of PointGoal navigation is to guide mobile robot to their destination in the shortest distance possible without a prioir map.  However, due to the environment uncertainty, finding a solution is complicated.
To address this issue, we propose a conscious frontier analysis model based on a partially observable Markov decision process. Our model uses synthetic maps for training and selects frontiers (points between known and unknown areas).  By leveraging a reinforcement learning framework for path planning, the model efficiently navigates without prior mapping, enhancing exploration and pathfinding capabilities to reach the PointGoal in unknown environments.
We utilize a modified belief-based version of the Bellman equation to assess the cost of failing to reach the goal, enabling the selection of frontiers with the least associated cost. Additionally, we train a modified ResNet18 model to identify the cost and valuable properties of each frontier. 
We evaluated our model's performance using the large-scale RGB-D indoor dataset Matterport3D on the Habitat simulator,  achieving a 90.7\% successful completion of the path in the environment, outperforming traditional frontier-based model by 27.9\%, active neural SLAM by 14.3\%, and learning augmented model by 2.8\%.   In certain paths, our model outperformed the Habitat simulator's state-of-the-art baseline normalized path length by 3.6\%.  Also, we reckon the efficacy of the model on the real robot, and it proved to be effective. 
This model supports 3D Lidar, 2D Lidar, and RGB-D perception, enabling exploration in complex environments before pinpointing the goal frontier, while synthetic maps reduce sampling biases in new environments.
\end{abstract}

\def\abstractname{Note to Practitioners}
\begin{abstract}
This paper tackles the problem of navigating mobile robot in environments where there are no pre-existing maps, which is common in fields like surveillance, search-rescue operations, and mining. Traditional methods often struggle with efficiency and reliability in these settings. Our proposed conscious frontier analysis model solves this by using synthetic maps for training and a reinforcement learning framework. This allows the robot to explore and navigate by selecting optimal frontiers,  which are transitional points between known and unknown areas. This method improves pathfinding efficiency and helps the robot handle the uncertainties in the environments. Key practical benefits include more efficient navigation, leading to faster and more reliable operations. The model is versatile, working with various perception systems like 3D LIDAR, 2D LIDAR, and RGB-D, making it adaptable to different robots and environments. It also improves exploration capabilities, enabling the robot to gather information efficiently before deciding on a path, ensuring better decision-making. While the model shows promising results, it depends heavily on the quality of synthetic maps and needs further optimization for specific environments. Future research could refine training methods and adapt the model for various practical applications. By integrating this model into existing robotic systems, practitioners can significantly improve the navigation capabilities of autonomous robots, boosting productivity and operational efficiency in dynamic and uncertain environments.
\end{abstract}


\section{Introduction}

\IEEEPARstart{M}{obile} robots have become prevalent in various industries like food delivery, logistics, and medical care, where prior maps of the environment are usually available. In contrast, applications such as surveillance, planetary exploration, mining, and rescue operations \cite{21ibanez} often lack prior maps due to the need for real-time environment information using available perceptions like RGB-D and 2D/3D LIDAR.  One of the primary tasks of these robots is to move to a particular destination, which can be translated into a PointGoal navigation task \cite {18anderson}, i.e., moving a distance in $x, y$ relative to its starting position without a prior map.  Traditional implementation of navigation typically requires prior mapping of the environment, followed by the utilization of navigation strategies such as dynamic window approaches, artificial potential fields, behavior-based models, and fast marching square algorithms  \cite{21ibanez}, all of which aim to avoid obstacles and reach the PointGoal.
 
However, these traditional strategies struggle to adapt in unstructured and dynamic environments that characterize critical scenarios like search-and-rescue or underground mining. Such environments present unique challenges including partial observability, dynamic obstacles, degraded sensing due to environmental factors (e.g., dust, debris, poor lighting), and real-time decision-making under uncertainty. Additionally, the time-sensitive and safety-critical nature of these domains demands efficient and reliable path planning strategies that do not rely on full environmental knowledge beforehand.

Unfortunately,  in unknown environments where complete maps are unavailable, the aforementioned navigation models prove ineffective. In such instances, alternative approaches become necessary. Recent research endeavors such as frontier-based models (FBM) \cite {97yamauchi}, active neural simultaneous localization and mapping (ANS) \cite {20chaplot}, and learning augmented model (LAM) \cite{18stein, 22li1} have effectively addressed PointGoal navigation challenges in scenarios with incomplete maps. 

In classical FBM, robots navigate to frontiers,  the points between known and unknown space in an occupancy grid map (OGM), to explore incomplete environments and ultimately reach PointGoal.  However, FBM, relying heuristically on greedy frontier selection, loses frontier importance and often results in longer paths to the PointGoal. ANS demonstrates efficacy in PointGoal navigation and exploration through a hierarchical framework: high-level controllers construct an OGM and replace heuristic methods with learning modules to predict sub-goals, while low-level controllers determine actions for traversing to those sub-goals. Nevertheless, predicted sub-goals can be distant or unreachable,  resulting in either no paths or paths to the PointGoal that are shorter than those in FBM but not necessarily optimal.

\IEEEpubidadjcol
Particularly promising is the LAM, which addresses the shortcomings of ANS regarding unreachable paths by employing a partially observable Markov decision process (POMDP). A POMDP is a framework within reinforcement learning (RL) that addresses decision-making problems where the agent lacks full visibility of the states of the environment. It is a generalization of the Markov decision process (MDP), capable of probabilistically handling uncertainties, such as noisy sensor observations, imperfect actions, and environmental changes.  Unlike MDPs, which assume full state observability, POMDPs utilize observations or belief instead of states to formulate the belief-based Bellman equation for choosing actions.  Despite its practical utility,  POMDP presents challenges due to its recursive nature, making it computationally expensive and intractable to approximate the optimal policy.  Sampling-based online algorithms \cite{22lauri} have been used to counteract the intractability problem inherent in POMDPs.  These algorithms implement search tree strategies that drastically decrease the recursion depth.

However, a sampling-based online algorithm can sometimes produce longer paths to the PointGoal due to limited control over the search space. LAM uses extended actions to address these challenges, which involve the robot moving a distance to evaluate its surroundings. While this approach helps manage intractability, it can result in increased path distances to the PointGoal or drifting away from the path. Furthermore,  LAM utilizes hierarchical approaches with high-level controllers using OGM as inputs to find frontier properties using POMDP. Multiple transitional and state probabilities were required to be trained offline to run the POMDP model online, possibly introducing longer paths to the PointGoal when experiencing a new environment. 

Acknowledging the pivotal role of input data in shaping model behavior and performance, it is essential to distinguish between the ANS and LAM models. When examining their input data, the ANS model is trained utilizing RGB images from real-time indoor datasets such as Matterport 3D \cite{21ramakrishnan} and Gibson \cite{18xia} in the Habitat simulator  \cite{19savva},  facilitating the creation of OGMs.  However, the ANS model's exclusive focus on OGMs may lead to myopic behavior in identifying relevant sub-goals. In contrast, the LAM model is trained with RGB-D images from the same datasets, prioritizing the generation of semantic maps that emphasize environmental objects but potentially overlook the significance of frontiers.

In summary, FBM overlooks the importance of frontiers due to the issue with greedy frontier selection. ANS can choose unreachable sub-goals and shows myopic behavior.  While LAM addresses unreachable frontier problems, it suffers from drifting away from the path because of its method for handling intractability and occasionally loses focus on frontier importance by emphasizing semantic maps.  These drawbacks result in longer paths or unreachable PointGoal. Additionally, using sensor-specific models restricts PointGoal navigation to certain kinds of robots.

In contrast to these existing methods, our proposed solution emphasizes generalizability across sensors, frontier-awareness for better sub-goal selection, and computationally efficient decision-making—tailored for unpredictable, partially observable settings like mining shafts, collapsed buildings, or rapidly changing surveillance zones. These domains require models that are robust to unseen spatial layouts and sensor noise, while delivering high success rates and short path lengths under operational constraints.

Thus, this paper proposes a conscious frontier analysis model (CFAM)  based on RL's value iteration algorithm with POMDP for learning-based path planning to select frontiers that can effectively lead to the PointGoal.  To address the intractability of standard POMDPs—largely caused by deep recursion in belief updates and long planning horizons—we introduce an abstraction that temporarily suspends future actions when evaluating frontiers. This abstraction simplifies the belief-based Bellman update by allowing the agent to evaluate failure cases early, without expanding all potential future action branches. By focusing on key frontiers and preemptively considering their failure scenarios, the model significantly reduces recursion depth, avoids unnecessarily long paths to the PointGoal, and prevents the generation of unreachable sub-goals. 

To support this abstraction, we employ a modified ResNet18 (ResNets) architecture \cite{16he}, to predict the distance cost of each frontier to the PointGoal.  Unlike the standard ResNet18, which is designed for image classification, our version is adapted to process OGMs and PointGoal information. The output of the network is a scalar value representing the estimated cost for each frontier.  This prediction is then used to compute the reward in the POMDP,  allowing the model to determine the expected value of each frontier and select the one with the lowest expected cost. The ResNets model is trained using synthetic OGM to focus on incomplete maps and calculate frontier distance costs by identifying significant frontier properties and thus mitigating the issue of overlooking frontier importance. Additionally, OGM is used as input to the CFAM to avoid myopic behavior.

In real-time, OGMs can be generated using 3D LIDAR, 2D LIDAR, or RGB-D inputs, enhancing the model's versatility across various robot sensors. By training ResNets on synthetic maps, the model effectively mitigates sampling issues and adjusts to biases introduced by new environments.  Calculating the frontier distance cost for the POMDP enables the proposed model to identify the shortest path to the PointGoal.  Additionally, the model's efficacy is evaluated on a large-scale RGB-D indoor dataset Matterport3D using the Habitat simulator and achieves a success rate for PointGoal navigation 90.7\%, surpassing LAM by 2.8\%,  ANS by 14.3\%, and FBM by 27.9\% Furthermore, the model is tested on real-time robots to validate its efficiency.

 The paper is structured as follows: Section \Romannum{2} describes the research work closely related to this paper and how categorically they can be organized for better understanding. In Section \Romannum{3}, the prerequisites such as POMDP, OGM, and frontier estimation are described. Section \Romannum{4} discusses the proposed CFAM in detail, elaborating on the neural model required for calculating frontier distance cost and describing the overall control mechanism for these components. Section \Romannum{5} covers the experimental setup and results,  showcasing the model's capabilities compared to baseline methods. Finally, Section \Romannum{6} summarizes the paper and provides possible future directions.

\begin{table*}[h]
\centering
\caption{Summary of PointGoal Navigation Methods}\label{summary}
\begin{tabular}{|l|l|c|c|c|c|c|c|c|c|}
\hline
\multicolumn{2}{|c|}{\multirow{2}{*}{Category}}                                           & \multicolumn{3}{c|}{Input}                                                                                                        & \multicolumn{1}{c|}{\multirow{2}{*}{End-to-end}} & \multicolumn{1}{c|}{\multirow{2}{*}{Hierarchical}} & \multicolumn{2}{c|}{Methods}                           & \multicolumn{1}{c|}{\multirow{2}{*}{Real time}} \\ \cline{3-5} \cline{8-9}
\multicolumn{2}{|c|}{}                                       & \multicolumn{1}{c|}{Visual}                    & \multicolumn{1}{c|}{LIDAR}                    & \multicolumn{1}{c|}{Hybrid}                     & \multicolumn{1}{c|}{}                            & \multicolumn{1}{c|}{}                              & RL                        & Neural Net                & \multicolumn{1}{c|}{}                     \\ \hline
\multirow{6}{*}{Map-based}     & Li \etal\cite{22li}                  &                                               &                                              & \multicolumn{1}{c|}{$\checkmark$}                & \multicolumn{1}{c|}{$\checkmark$}               & \multicolumn{1}{c|}{}                              & $\checkmark$             & $\checkmark$              & \multicolumn{1}{c|}{$\checkmark$}          \\ \cline{2-10}
                               & Georgakis \etal\cite{22georgakis}    & \multicolumn{1}{c|}{$\checkmark$}               &                                              &                                               & \multicolumn{1}{c|}{$\checkmark$}               & \multicolumn{1}{c|}{}                              & $\checkmark$             & $\checkmark$              & \multicolumn{1}{c|}{}                     \\ \cline{2-10}
                               & Stefanini \etal\cite{22stefanini}                        &                                               & \multicolumn{1}{c|}{$\checkmark$}               &                                               & \multicolumn{1}{c|}{}                           & \multicolumn{1}{c|}{$\checkmark$}                  & $\checkmark$             & $\checkmark$              & \multicolumn{1}{c|}{$\checkmark$}          \\ \cline{2-10}
                               & Li \etal\cite{22li1}                                     & \multicolumn{1}{c|}{$\checkmark$}               &                                              &                                               & \multicolumn{1}{c|}{$\checkmark$}               & \multicolumn{1}{c|}{}                              & $\checkmark$             & $\checkmark$              & \multicolumn{1}{c|}{}                     \\ \cline{2-10}
                               & Yue \etal\cite{24yue}                                    &                                               &                                              & \multicolumn{1}{c|}{$\checkmark$}                & \multicolumn{1}{c|}{$\checkmark$}               & \multicolumn{1}{c|}{}                              &                          & $\checkmark$              & \multicolumn{1}{c|}{}                     \\ \cline{2-10}
                               & Jin \etal\cite{22jin}                                    & \multicolumn{1}{c|}{$\checkmark$}               &                                              &                                               & \multicolumn{1}{c|}{}                           & \multicolumn{1}{c|}{$\checkmark$}                  & $\checkmark$             & $\checkmark$              & 
\multicolumn{1}{c|}{}                     \\ \hline
\multirow{7}{*}{Non-map-based} & Shen \etal\cite{23shen}                                  & \multicolumn{1}{c|}{$\checkmark$}               &                                              &                                               & \multicolumn{1}{c|}{$\checkmark$}               & \multicolumn{1}{c|}{}                              & $\checkmark$             &                          & \multicolumn{1}{c|}{}                     \\ \cline{2-10}
                               & Cao \etal\cite{23cao}                                    & \multicolumn{1}{c|}{$\checkmark$}               &                                              &                                               & \multicolumn{1}{c|}{$\checkmark$}               & \multicolumn{1}{c|}{}                              & $\checkmark$             & $\checkmark$              & \multicolumn{1}{c|}{}                     \\ \cline{2-10}
                               & Xiao \etal\cite{23xiao}                                  & \multicolumn{1}{c|}{$\checkmark$}               &                                              &                                               & \multicolumn{1}{c|}{$\checkmark$}               & \multicolumn{1}{c|}{}                              &                          & $\checkmark$              & \multicolumn{1}{c|}{}                     \\ \cline{2-10}
                               & Bono \etal\cite{24bono}                                  &                                               &                                              & \multicolumn{1}{c|}{$\checkmark$}                & \multicolumn{1}{c|}{$\checkmark$}               & \multicolumn{1}{c|}{}                              & $\checkmark$             & $\checkmark$              & \multicolumn{1}{c|}{$\checkmark$}          \\ \cline{2-10}
                               & Cao \etal\cite{23cao2}                                    &                                               &                                              & \multicolumn{1}{c|}{$\checkmark$}                & \multicolumn{1}{c|}{}                           & \multicolumn{1}{c|}{$\checkmark$}                  & $\checkmark$             & $\checkmark$              & \multicolumn{1}{c|}{}                     \\ \cline{2-10}
                               & Gao \etal\cite{23gao}                                    &                                               &                                              & \multicolumn{1}{c|}{$\checkmark$}                & \multicolumn{1}{c|}{}                           & \multicolumn{1}{c|}{$\checkmark$}                  & $\checkmark$             & $\checkmark$              & \multicolumn{1}{c|}{}                     \\ \cline{2-10}
                               & Chang \etal\cite{24chang}                                &                                               &                                              & \multicolumn{1}{c|}{$\checkmark$}                & \multicolumn{1}{c|}{}                           & \multicolumn{1}{c|}{$\checkmark$}                  &                          & $\checkmark$              & 
\multicolumn{1}{c|}{}                     \\ \cline{2-10}
                               & Wijmans \etal\cite{20wijmans}                                    & \multicolumn{1}{c|}{$\checkmark$}               &                                              &                                               & \multicolumn{1}{c|}{$\checkmark$}               & \multicolumn{1}{c|}{}                              & $\checkmark$             & $\checkmark$              &
\multicolumn{1}{c|}{$\checkmark$}          \\ \hline
\end{tabular}

\end{table*}

\section{Related Works}
The literature on PointGoal navigation can be organized into two main categories: map-based navigation and non-map-based navigation. Map-based navigation generates or uses OGMs as input, while non-map-based navigation relies on other forms of inputs. Within PointGoal navigation,  the literature can be further categorized based on input types into visual-based, LIDAR-based, and hybrid inputs that combine both visual and LIDAR data. Additionally, based on working principles, the literature is divided into hierarchical approaches, which use high-level and low-level controllers, and end-to-end approaches that directly produce robot actions from input data.

In non-map-based navigation, visual-based and hybrid inputs are prominent. For example,  Shen \etal\cite{23shen} employed visual inputs with a RL policy guided by a transformer's attention mechanism to predict the robot's next pose. Cao \etal\cite{23cao} developed an unsupervised visual odometry pipeline that uses depth and edge information for pose estimation and direction prediction. Similarly,  Xiao \cite{23xiao} combined language and scene understanding to guide the robot using visual relationship detection and landmark feature extraction.

Hybrid inputs in non-map-based navigation reduce reliance on visual data for localization. Bono \etal\cite{24bono} combined visual and LIDAR observations using dead reckoning and external LIDAR localization, with varied navigation subgoals. Cao \etal\cite{21cao, 23cao2} utilized a hierarchical approach where a local planner finds the shortest path within a nearby area and a global planner determines a path through key points outside this area. Gao \cite{23gao} implemented a high-level policy that encourages exploration by strategically placing subgoals, while Chang \etal\cite{24chang} created a graph from a floorplan and processed sensor data to estimate the robot's position and plan paths.

In contrast,  map-based navigation often provide better spatial information. Georgakis \cite{22georgakis} introduced an occupancy map predictor using depth observations integrated via Bayesian updates to balance exploration uncertainty, traversability, and path length with RRT for path planning. Jin \etal\cite{22jin} used a hierarchical approach comprising a visual simultaneous localization and mapping (SLAM) module for generating robot pose and OGMs, a global planner for local waypoints, and a deep RL-based local planner that uses spatial and non-spatial inputs to plan safe actions.

LIDAR-based inputs are also notable, such as the approach by Stefanini \etal\cite{22stefanini}, which classifies 3D LIDAR measurements based on discrepancies with the initial map and updates cell states based on detected changes, while neglecting highly dynamic obstacles for long-term map updates.

Hybrid inputs for navigation, such as that by Li \etal\cite{22li1}, used a hierarchical approaches for PointGoal navigation with POMDP to handle uncertainties in the environment. Here, the high-level controller selects frontier subgoals with a U-Net, while the low-level controller creates a motion plan to reach these subgoals and updates the map.  Yue \etal\cite{24yue} included a waypoint predictor using a 2D LIDAR occupancy mask and a navigator with a "reselection after collision" strategy to prevent the robot from getting stuck.

In summary, non-map-based navigation methods, such as decentralized distributed proximal policy optimization (DD-PPO) by Wijmans \etal\cite{20wijmans}, represent the state of the art due to their advanced learning techniques. These methods excel in environments where data-driven approaches can learn complex regularities and subtle cues, although they may sometimes struggle to find the optimal path. On the other hand, map-based navigation methods offer robustness and efficiency by leveraging learned properties of frontiers and predicting layout priors and occupancy probabilities, leading to more consistent navigation in dynamic environments. Non-map-based methods, while data-intensive, have the potential to increase robustness through complex data patterns. Conversely, map-based models, particularly those using POMDP, are more data-efficient and can handle uncertainty effectively. Table  \ref{summary} illustrates the various research works and their categorization. It is also noted that very few models have real-time implementations, suggesting an area for future development. Combining map-based navigation with hierarchical approach and POMDP could potentially address many of the challenges faced by both map and non-map navigation models, providing a more comprehensive solution to PointGoal navigation issues.

Although prior studies have explored synthetic maps, frontier-based exploration, and POMDP frameworks for PointGoal navigation, our approach advances these concepts by integrating them into a more generalized, sensor-agnostic model with a focus on computational efficiency and frontier-awareness, ensuring better performance and applicability in complex, real-world environments.

\section{Prerequisite}
This section represents the belief-based POMDP and its mathematical model utilized for PointGoal navigation. Additionally,  it explains the process of acquiring the OGM and the identification of frontiers crucial for the belief-based POMDP model in charting the path to the PointGoal. 
\subsection{Model Based Decision Process}

To guide a robot to its destination, a comprehensive understanding of its surroundings and positioning is crucial.  Learning algorithms, particularly RL algorithms,  use current information about the robot's position in the environment (states) to generate actions and receive rewards based on those actions. Specifically, RL's value iteration algorithm iteratively updates the value function with rewards and selects actions to maximize the value function for the given states. In scenarios of environmental uncertainty where robot states cannot be directly observed, models like POMDP analyze the environment based on available knowledge to make informed decisions. Here, partial state information (comprising the current map, available frontiers, and the PointGoal) is incorporated into the POMDP as belief states.

Similar to a MDP, the optimal value function is calculated. In POMDPs, the belief state is considered instead of the state. Therefore, the optimal value function for the given belief state  ${V}^{*}(b)$ is calculated using a belief version of the Bellman equation  \cite{22lauri}:
\begin{equation}\label{Eq_beliefbellman}{V}^{*}(b)\gets \max_{a_t} {R}\left( b,a_t \right)+\gamma\sum_{{o}'}{P}\left({o}' |b,a_t\right) {V}^{*}\left( {b}^{a_t,o'} \right)\end{equation}

The belief equation (\ref{Eq_beliefbellman}) involves the immediate reward ${R}$ received when taking action $a_t$ and the expected future value. In this work, the belief $b$ is a tuple of map $m_t$,  action $a_t$ and PointGoal $g$. The expected future value takes into account a discount factor $\gamma$, which determines the importance of future value relative to immediate rewards.  Additionally, it considers the expected value of the next belief state ${b}^{a_t,o'}$ after taking action $a_t$ in belief state $b$,  taking into account all possible future observations $o'$ and their respective probabilities ${P}\left({o}' |b,a_t\right)$. The objective is to iteratively update  ${V}^{*}(b)$ until convergence.

\subsection{Occupancy Grid Map}
The OGM $m_{t}$ is the bird's-eye-view representation of the environment in the form of grids, consisting of obstacles and free space. In 2D lidar, OGM can be created using SLAM techniques like Karto \cite{10kurt, 19gao} and g-mapping \cite{23tian}. The OGM provides structural information around the robot's current and previous locations, indicating three values: $-1$ for unknown occupancy, $1$ for occupied space, and $0$ for free space. 
\begin{definition}[\bf{Occupancy Grid Map}]
Let the OGM $m_t$ be a square matrix of size $M \times M$ in which each element ${m_t}({i,j}) $ assumes the value of 0, 1, or -1. Formally,
\[
\begin{aligned}
m_t \in \mathbb{R}^{M \times M} \text{such that}  \; &{m_t}({i,j}) \in \{0, 1, -1\},\\
 & \forall i,j \in \{1, 2, \ldots, M\}.
\end{aligned}
\]
\end{definition}

This information is essential for the robot to navigate safely and efficiently in its environment. Similarly,  3D LIDAR and RGB-D information of the environment can be converted into point-cloud data representing each point in a 3D Cartesian coordinate \cite{13armin, 24gongfa, 22lichenping}.  Point-cloud data can be further transformed into OGM \cite{18peter, 18sascha, 16martin}.

\subsection {Frontier Estimation}
Frontiers are the boundary points between free space and unknown space within the OGM.  Not all points qualify as frontiers; only those that satisfy the rule of eight connected neighbors \cite{97yamauchi, 19juraj} are included in the frontiers.  In addition, unreachable frontiers are removed from the frontier set to improve accuracy.

\begin{definition}[\bf{Key Frontier}]
The frontiers set $F$ is defined as,
\[ 
\begin{aligned}
F = & \{m_t(i, j) \mid {m_t}({i,j}) = 0, \, \text{and} \, \\
& \exists \text{ neighbour } (i', j') \text{ such that } {m_t}({i',j'}) = -1\}.
\end{aligned}
\]
\end{definition}
The frontier set $F$ undergoes clustering using the k-means algorithm \cite{23kenger}, resulting in the formation of $k$ clusters $\{  {FC_t}^{(1)},   {FC_t}^{(2)},  \ldots,  {FC_t}^{(k)} \}$ and their respective centroids are denoted as $ \{ {f_t}^{(1)},{f_t}^{(2)}, \ldots  {f_t}^{(k)} \}$ with.
\begin{equation} \label{Eq_key_frontier}{f_t}^{(l)} \in {FC_t}^{(l)} \subseteq F \end{equation}
In (\ref{Eq_key_frontier}) , ${f_t}^{(l)}$ represents the key frontier used for finding the path to the PointGoal. 

To navigate effectively, the robot must reach these key frontiers and assess the probability of reaching the PointGoal. In typical POMDP models, an action is required to calculate the expected value, often involving fixed actions that move the robot toward the frontiers. Instead of achieving this indirectly, we propose directly considering frontiers as actions. This approach assumes that lower-level controllers will appropriately command the robot to reach the selected frontier.  Given the presence of multiple frontiers within a map, we treat these frontiers as action sets.

\begin{definition}[\bf{Action set}]
The action set $A(m_t)$ for the given map $m_t$ comprises key frontiers
\[ A\left(m_t\right)= \{ {f_t}^{(1)},{f_t}^{(2)}, \ldots  {f_t}^{(k)} \}. \]
 
\end{definition}
Modifying action set $A\left(m_t\right)$ with respect to key frontiers enables the robot to select one key frontier, i.e., action $a_t$ to explore the environment and find the potential pathways toward the PointGoal.

\section {Conscious Frontier Analysis Model}
This section develops the proposed CFAM, which integrates a modified belief-based POMDP for learning-based path planning. By introducing an abstraction to handle intractability, CFAM optimizes expected value computations with a specific focus on selecting frontiers to reach the PointGoal. The section also details the calculation of immediate rewards through frontier distance cost computation using ResNets, detailing the training process and data generation. Additionally,  the hierarchical control structure of CFAM is explained, outlining how high-level controllers guide the robot to selected frontiers and illustrating the complete operational workflow.

\subsection{Optimized Expected Value by Abstraction}
The iterative nature of (\ref{Eq_beliefbellman}) leads to significant time consumption and requires more actions to obtain an optimal solution. Specifically, the term, \begin{equation*}\sum_{{o}'}{P}\left({o}' |b,a\right){V}^{*}\left( {b}^{a_t,o'} \right)\end{equation*} in (\ref{Eq_beliefbellman}) is the expected future value for all possible future observations $o'$,  which is computationally expensive due to the need to consider multiple future time steps.  

To address this, we introduce an abstraction wherein actions are temporarily suspended. In this abstraction, after choosing a key frontier, the robot evaluates the possibility of not reaching the PointGoal by calculating the cost for reaching PointGoal and assumes potential failures by switching to subsequent key frontiers at that timestep. This approach circumvents the recursive explosion of belief states by replacing deep trajectory expansion with a higher-level evaluation of potential failure paths. In essence,  this method leverages key frontiers to mitigate recursion and overcome the computational complexity, setting it apart from previous approaches like LAM. The model calculates the associated costs of potential recursion and failure for each frontier, selecting the one with the minimal cost for reaching the PointGoal. 

Consequently,  the map remains unchanged, and the visited actions $a_t$ are eliminated from the action set, leading to ${{A}\left(m_t\right)} \setminus {a}_{t}$. This prevents the robot from exploring previous actions and reduces the search space during calculation.  As a result, the modified equation to calculate the optimal expected value $V^*$ becomes:

\begin{equation}
\begin{aligned}\label{Eq_modifiedbellman}
{V}^{*}\left( {m}_{t},{a}_{t},{g}\right)\gets & {R}_{f}\left( {m}_{t}, {a}_{t}, {g} \right) \\
& + \min_{a_{t+1} \in A\left(m_t\right) \setminus {a_{t}} } {V}^*\left({m}_{t}, a_{t+1}, {g} \right)
\end{aligned}
\end{equation}
where the expected value ${V}^{*}$ for a given map ${m}_{t}$, action $a_t \in A(m_t)$, and PointGoal $g$ are calculated based on the cost ${R}_{f}$ for the chosen key frontier and the minimum expected value for next time step, aiming to minimize the cost of potential failures and reach the PointGoal via the shortest path possible.

\subsection{Frontier Distance Cost} 
The cost  $R_f$ in (\ref{Eq_modifiedbellman}) represents the cost incurred when traversing the selected key frontier. To compute $R_f$, the distance to the PointGoal via the key frontier is estimated indirectly, using the frontier distance cost  $C_{{f_t}^{(l)}} $ determined by a trained neural network model. This approach necessitates training the model across diverse scenarios. The trained model should exhibit the following characteristics:

\begin{figure*}[!t]
\centering
\includegraphics[width=6in]{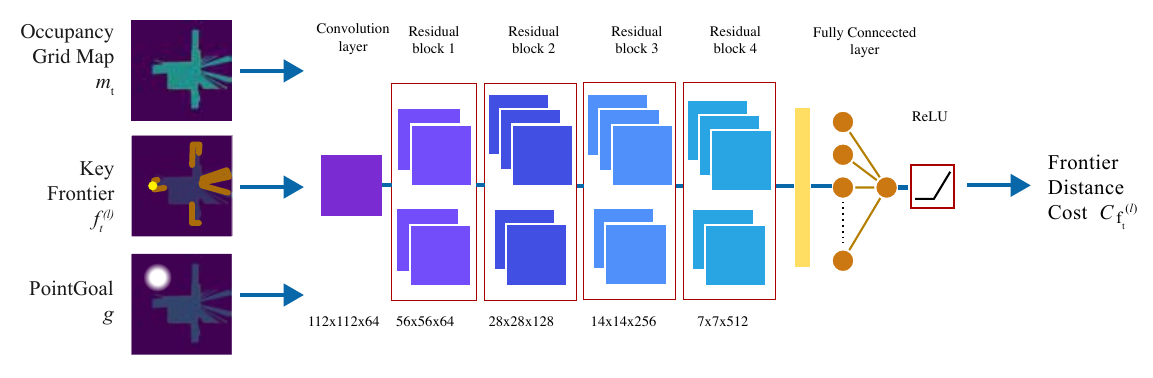}
\caption{Training proposed CFAM ResNets model with occupancy map $m_t$,  key frontier $f_t^{(l)}$ and PointGoal position $g$ .}
\label{training}
\end{figure*}

\begin{itemize}
\item The trained model should be able to reason with the direction of the PointGoal and the key frontiers closest to it.
\item If the chosen key frontier does not lead to the PointGoal, the learned model should be able to choose a key frontier from a different direction, considering that the PointGoal can only be reached by traveling in the opposite direction.
\end{itemize}
These properties can be managed by using a ResNets model, which consists of a stack of convolution layers that can learn the attributes of image inputs. Specifically, sets of two convolution layers form a residual block with a residual connection. A residual block effectively addresses the vanishing gradient problem in deep neural networks. It consists of layers where the input is passed through convolutional layers, batch normalization, and activation functions. The residual block contains a skip connection that bypasses one or more layers, directly adding the input to the output of the stacked layers. This structure helps the network learn identity functions more efficiently, maintaining gradient flow, and facilitating the training of deeper networks. 

The ResNets model is modified in two key ways to adapt it for scalar cost prediction:
\begin{itemize}
\item {\bf Input Representation Change}: Instead of RGB images, the model receives a 3-channel image constructed from the map $m_{t}$, the frontier location $f_{t}^{(l)}$, and the PointGoal $g$. Each of these components is encoded into a separate image channel. This allows the model to jointly understand the environment structure, frontier location, and goal direction.

\item {\bf Output Layer Modification}: The original classification head is replaced with a fully connected regression layer followed by a ReLU activation. This enables the model to produce a continuous scalar value (the predicted cost) instead of a class label.
\end{itemize}
These modifications allow the model to not only handle spatial reasoning from visual data but also predict a meaningful numerical value representing the cumulative cost $R_f$ of reaching the PointGoal via a frontier.

\begin{equation}\label{Eq_fci}
{R}_{f}\left( {m}_{t}, {a}_{t}, {g} \right)= \left\{   \begin{array}{ c l }
    C_{{f_t}^{(l)}}, & \quad \textrm{if }  C_{{f_t}^{(l)}} < M^2 \\
    M^2  ,               & \quad \textrm{otherwise}.
  \end{array}
\right.
\end{equation}
The cumulative cost ${R}_f$ is determined by the frontier distance cost $ C_{{f_t}^{(l)}}$  using (\ref{Eq_fci}), where $M^2$ denotes map size.

\begin{figure}[!t]
\centering
\includegraphics[width=3.5in]{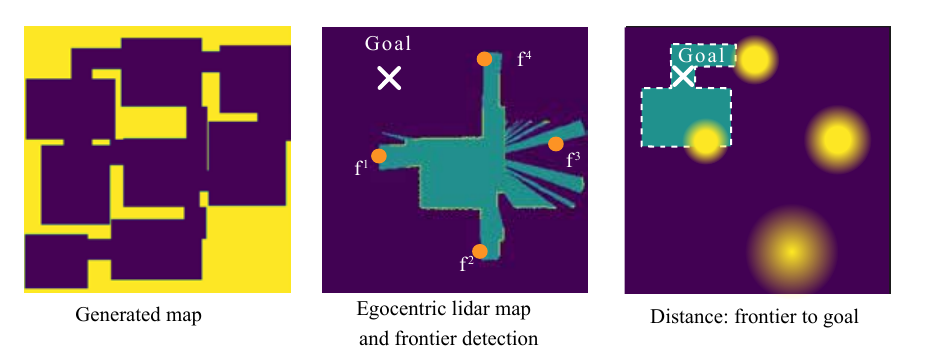}
\caption{Data generation using synthetic map, along with lidar look-a-like view comprising of available frontiers and distance to PointGoal from every frontiers.}
\label{data_gen}
\end{figure}

\subsection{Data Generation} Data collection plays a crucial role in training ResNets and is a fundamental step that directly impacts the performance and accuracy of the model. To train the ResNets, input and output data are required.  While previous approaches relied on real-world perception data for input,  like Gibson \cite {18xia} and Matterport3D \cite{21ramakrishnan},\cite {19savva}, which contain RGB-D information, our method utilizes OGM as input for both training and model execution. OGMs offer a focused representation of frontier properties relevant to unexplored areas.  

Generating OGMs from existing real-world perception data limits the size of the training set and may not improve the model's performance or generalize to unseen data. To overcome this limitation and enable ResNets to generalize effectively,  we use a data generation method that involves manually creating multiple maps that are similar to OGMs.  A synthetic map-producing module \cite {17spencer} is utilized to generate maps that bear similarity to real-world maps. Room sizing and paths are randomly altered to help the model reduce sampling bias.  These maps simulate a broad spectrum of architectural layouts—ranging from structured office environments to irregular residential spaces—enhancing the model's exposure to different topological challenges. Fig. \ref{data_gen} shows that the generated maps can be reduced to have a lidar-based occupancy map, and the key frontiers of that map are found.

\subsection{Training} 
The generated data is preprocessed to produce the input and output data. For the output data, a random position is selected as the PointGoal and the map is transformed into a distance map that records the distance to the PointGoal from each pixel using the Dijkstra algorithm \cite {17qing}.  Dijkstra was selected for its deterministic nature and ability to compute accurate shortest-path distances over grid maps with guaranteed optimality, which is crucial for generating precise supervision signals for frontier cost learning.  Similarly, for the input data, a random unoccupied position is selected, and a $360 ^{\circ}$ lidar-like map is generated, covering only a 16 m radius. From this map, key frontiers are calculated, along with the PointGoal as in Fig. \ref{training}. The map,  PointGoal,  key frontier, and distance to the PointGoal are then used to train the ResNets model with L1 loss and Adam optimizer.

To enhance real-world performance, the model is first pretrained on synthetic maps to develop a robust key frontier selection strategy while minimizing overfitting to specific layouts. To bridge the sim-to-real gap, domain randomization is applied to the generated dataset, introducing variations in room size, sensor noise, and occlusions. This framework not only augments the size of the training corpus but also ensures that the learned model does not overfit to specific room geometries or object placements seen during training.  By training on a diverse and randomized synthetic dataset, the ResNets model becomes capable of making accurate frontier cost predictions in previously unseen environments, thus addressing sampling bias and improving robustness. Furthermore, this fine-tuning process ensures the model remains effective in diverse real-world environments by utilizing only OGMs from different sensor modalities such as 3D LIDAR, 2D LIDAR, and RGB-D while maintaining robust navigation performance across varying scene complexities.

\begin{algorithm}
    \caption{CFAM Hierarchical Control}\label{globalnav}
    \begin{algorithmic}
        \STATE  Intialise robot with empty OGM $m_{t}$ and define long term PointGoal $g$	
            \WHILE{reach PointGoal $g$}
                \STATE Calculate OGM $m_t$
                \STATE Calculate frontier $F$ 
 		\STATE Calculate key frontier ${f_t}^{(l)}$.
		\STATE $A\left(m_t\right)=\{ {f_t}^{(1)},{f_t}^{(2)}, \ldots  {f_t}^{(k)} \}$
                \FOR{all key frontiers}
                		\STATE Calculate frontier distance cost
			\STATE $ {R}_{f}\left( {m}_{t}, {a}_{t}, {g} \right)=  C_{{f_t}^{(l)}},  a_t \in A\left(m_t\right)$
			\STATE Calculate $V^*$ for given key frontier
			\STATE $ \begin{aligned} {V}^{*}\left( {m}_{t},{a}_{t},{g}\right)=  & {R}_{f}\left( {m}_{t}, {a}_{t}, {g} \right) + \\ & \min\limits_{a_{t+1} \in A\left(m_t\right)-{a_{t}} } {V}^*\left({m}_{t}, a_{t+1}, {g} \right)\end{aligned}$
	\ENDFOR
                \STATE  Selected key frontier $ {f_t}^{(*)} = \argmin\limits_{a_t \in A\left(m_t\right)} {V}^{*}\left( {m}_{t},{a}_{t},{g}\right)$
		\STATE Send  $ {f_t}^{(*)}$ to local planner for optimal path
		\STATE Obtain velocities/ actions from local planner

            \ENDWHILE
    \end{algorithmic}
\end{algorithm}

\begin{figure}[!t]
\centering
\includegraphics[width=3.5in]{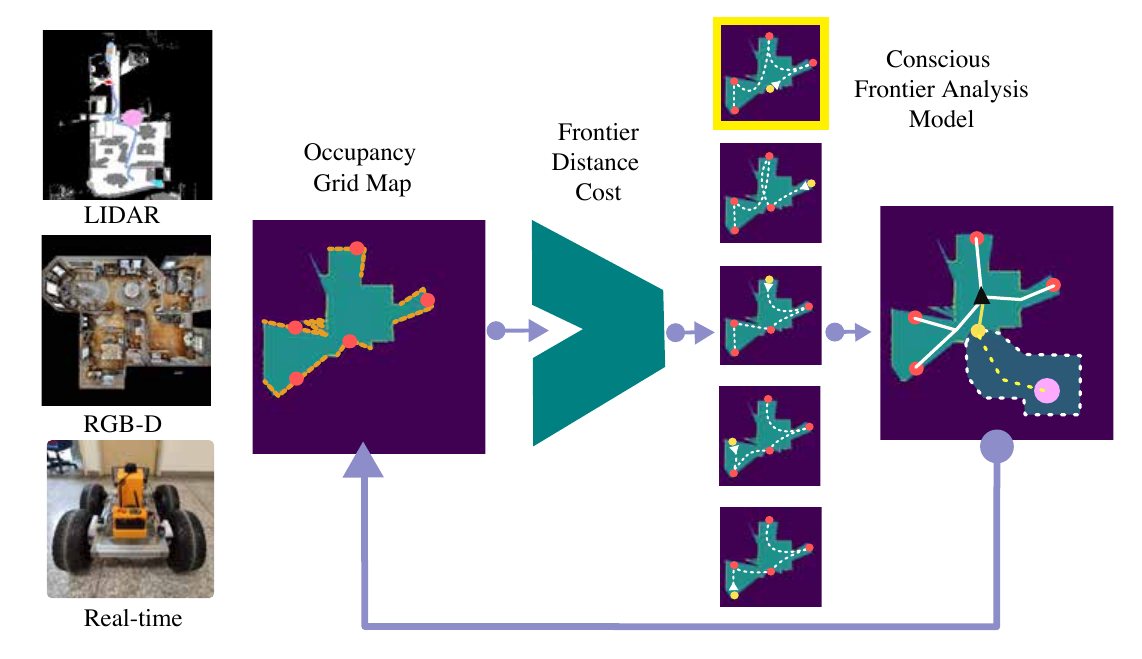}
\caption{CFAM utilizes 3D/2D lidar and RGB-D to calculate and predict the best key frontier to reach the PointGoal.}
\label{overall}
\end{figure}

\subsection {Hierarchical Control}
Fig. \ref{overall} illustrates the hierarchical approach employed by the proposed CFAM. At a high level, CFAM operates as a planner that selects key frontiers, with a local planner responsible for controlling the robot to reach these key frontiers.  This hierarchical approach, shown in Algorithm \ref{globalnav}, involves selecting optimal key frontiers in the global navigation stack and sending them to the local navigation stack. The local navigation stack then converts these choices into actions or velocities, as dictated by the simulator. 

In the global navigation stack, an OGM is generated using 2D/3D LIDAR or RGB-D data, and key frontiers are identified as in  Fig. \ref{overall}.  The ResNets model then calculates the frontier distance cost $ C_{{f_t}^{(l)}}$ and the modified belief-based Bellman equation determines the expected value $V^*$ for each key frontier. The model outputs the minimum score \[ \argmin\limits_{a_t \in A\left(m_t\right)} {V}^{*}\left( {m}_{t},{a}_{t},{g}\right)\] which is used to select the best key frontier ${f_t}^{(*)}$. 

The local navigation is responsible for executing actions to reach the selected key frontier. Using path planners like the Dijkstra algorithm, A*,  RRT \cite{20wang, 20wang1, 24meng} , the path from the robot's position to the selected key frontier is determined. This path is then sent to the controllers to perform robot actions. The process continues until the PointGoal is reached.  While various planners are supported, Dijkstra is particularly favored in controlled simulations and training pipelines due to its completeness and consistent distance estimation, aiding in robust frontier evaluation and distance-based decision making.

To enhance generalizability in real-world scenarios, our hierarchical approach is designed to handle a variety of scene layouts, including open spaces, cluttered indoor environments, and narrow corridors. The integration of learning-based frontier selection and traditional path planners allows the model to adapt dynamically to new environments without requiring prior maps. By supporting multiple sensor modalities (3D LIDAR, 2D LIDAR, and RGB-D), CFAM can function effectively in different real-world conditions, compensating for occlusions and partial observability. Additionally, the hierarchical framework enables real-time decision-making by balancing high-level planning with precise local navigation, ensuring robust performance across diverse and complex environments.

\section{Experiments}
This section presents the results obtained from running the CFAM model and compares them with other approaches. It details the hardware configuration and algorithm parameters used for key frontier selection, highlighting the advantages of our model in various environments.

\subsection{Simulator}

   A Habitat and ROS gazebo simulator was used for simulation-based testing. The Habitat simulator utilized the Matterport MP3D's \cite{21ramakrishnan} test setup dataset, which consisted of 18 3D environments. In each environment,  an average of 32 episodes were conducted, with the starting point and PointGoal varying for each episode. The experimental setup included a computational load with an Intel core i9 with 62 GB of RAM and an Nvidia RTX 3080.

Because the Habitat simulator uses RGB-D perceptions,  the camera was rotated at every position for $90 ^{\circ}, 180 ^{\circ}, 270 ^{\circ}, 0 ^{\circ}$ to acquire $360 ^{\circ}$ rotational depth images. Subsequently, a 3D Lidar look-alike OGM was created with a sensor resolution of $256 \times 256$. The simulator executed 3 actions, namely $\textsf{ {move\_forward}}$ of 0.25 m, $\textsf{ {turn\_left}}$, $\textsf{ {turn\_right}}$ of $30^{\circ}$, and $\textsf{ stop}$ by default,  \cite{19savva}.

\begin{figure}[!ht]
\centering
      \subfloat[]{\includegraphics[width=3.5in]{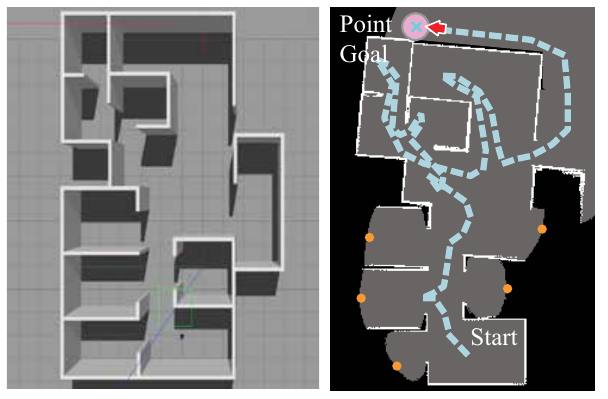}}
\qquad
  \subfloat[]{\includegraphics[width=3.5in]{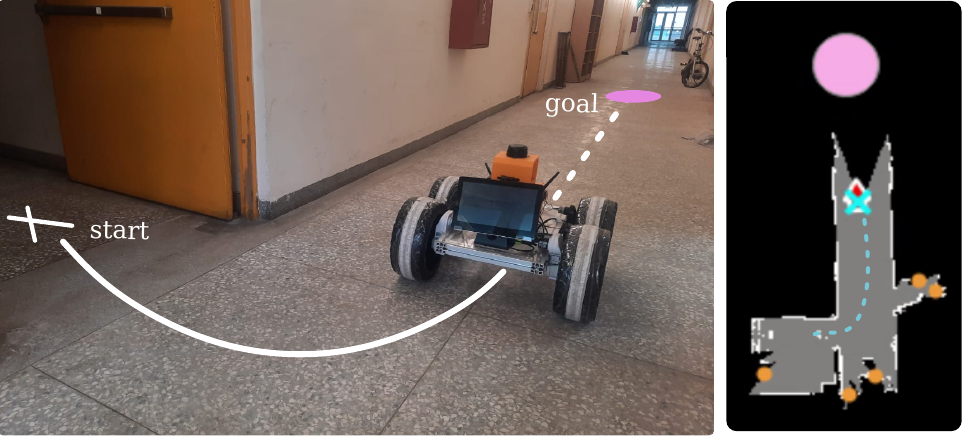}}
\caption{(a) Implementation and testing of CFAM on virtual environment using Gazebo simulator.(b) Real-world experiment and CFAM implementation for path planning.  }
\label{robot}
\end{figure}

 In the ROS gazebo simulator, a 100 $\textrm m^{2}$ area 3D environment was employed with the built-in editor,  shown in Fig. \ref{robot}(a). The model turtle bot-3 burger was tested in this environment with a maximum speed of 0.22  $\textrm m/ \textrm s$. The robot was controlled using linear and angular velocity. The behavior-based controllers in \cite{19manoharan} were used to facilitate the conversion of the path into velocities. The turtle bot's 2D Lidar was utilized with SLAM packages from the turtle bot's official website for creating OGMs to implement our model. For real-world testing, we employed an in-house custom-made skid steering type ROS-controlled robot with 16 $\textrm m$ 2D RPlidar and realsense depth camera D435, shown in Fig. \ref{robot}(b).

ResNets architecture comprises one convolution layer, eight residual blocks, and a fully connected layer, totaling 18 stacked layers with a ReLU activation layer to control the output. To calculate frontier distance cost,  the ResNets model was trained using a dataset of 20000 training maps, along with 5000 validation and 5000 test maps. The model was updated using L1 loss with Adam optimizer. Hyperparameters for training included 100 epochs with a batch size of 5.

The effectiveness of a navigational model is assessed based on the success rate for PointGoal reaching and normalized path length (SPL) \cite{18anderson} criteria. The success rate for PointGoal reaching $S$ evaluates the completion of the episode by reaching the PointGoal within a distance of 0.2 m. SPL is a stringent metric that focuses on the shortest path:
\begin{equation*}\text{SPL}= S \frac{ l}{\max\left(l,p\right)} \end{equation*}
where $l$ represents the length of the shortest path to the PointGoal and $p$ represents the path traveled by the robot. Any deviation from the shortest path results in an SPL value of less than 1; an SPL value above 0.5 is considered acceptable for a good navigational model.  SPL was chosen as a primary metric because it balances both success and path efficiency, penalizing unnecessarily long or inefficient paths—an important consideration in complex environments with multiple navigational choices and obstacles.

SoftSPL is an extended version of SPL that places greater importance on robots reaching their PointGoal:
\begin{equation*}
\text{SoftSPL }= \max\left(0, 1-\frac{d_g}{l}\right)  \frac{ l}{\max\left(l,p\right)}\end{equation*}
where $d_g$ is the distance to the PointGoal, replacing the success rate for PointGoal reaching $S$ variable with the normalized distance to the PointGoal. SoftSPL was adopted to provide a smoother and more informative gradient of performance, especially in failure cases. It accounts for near-success attempts, making it more suitable for evaluating models in large-scale and partially observable environments where perfect success is not always attainable but efficient navigation is still achieved.
Compared to raw success rate or total episode reward, these metrics offer a more robust, interpretable, and fine-grained evaluation of the model’s navigational capabilities across varied terrain and path complexity.

\begin{figure}[h]
      \centering
      \subfloat[]{\includegraphics[width=.2\textwidth]{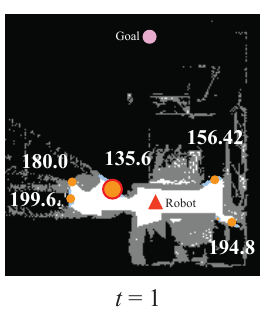}}
      \qquad
      \subfloat[]{\includegraphics[width=0.189\textwidth]{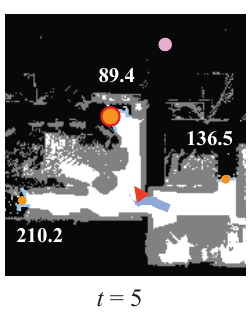}}
      \qquad
      \subfloat[]{\includegraphics[width=.2\textwidth]{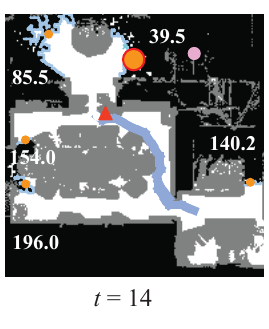}}
  	\qquad
      \subfloat[]{\includegraphics[width=.2\textwidth]{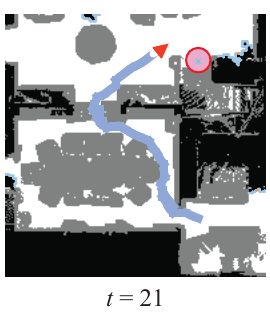}}
  \caption{Frontier Importance Over Time: The proposed CFAM uses ResNets to predict the frontier distance cost for each frontier, selecting the lowest score as the subgoal to reach the PointGoal. (a) At $t = 1,$ the initial map shows frontier distance costs. (b) By $t = 5$, frontiers closer to the PointGoal exhibit lower frontier distance costs. (c) At $t = 14$, costs are further reduced for frontiers near the PointGoal. (d) Finally, at t = 21, the PointGoal is detected.}
  \label{front_imp}
\end{figure}

\subsection{PointGoal Navigation Baselines}
We assessed the efficacy of our CFAM PointGoal model by comparing it with a range of baselines, namely, FBM \cite{97yamauchi}, ANS \cite{20chaplot}, LAM \cite{22li,22li1}, and DD-PPO\cite{20wijmans}. FBM was chosen due to its simplistic approach of selecting a frontier by considering unknown spaces as unoccupied. ANS is a neural-based learned model that uses RL, and it employs a hierarchical approach with a global policy for PointGoal using an OGM and agents' past positions. LAM  is a POMDP-based model that utilizes multiple probability distributions, focusing on robot position and PointGoal. DD-PPO represents the state-of-the-art baseline model in the Habitat simulator, utilizing visual data to generate direct actions for the robot, thus operating as a non-map-based model; it serves to illustrate the potential of employing less complex map-based models to achieve near-optimal results compared to non-map-based models.

\subsection{Comparitive Results}

Training our model with a synthetic dataset using ResNets proved effective in achieving higher frontier importance, as ResNets captured the importance of each key frontier in the map through the frontier distance cost. Fig. \ref{front_imp} depicts the frontier distance cost calculation using the ResNets model in a 3D environment with an area less than 200 $\textrm{m}^2$ and a start-to-PointGoal geodesic distance of 11.2 m.  

At the initial time step,  $t=1$, in Fig. \ref{front_imp}(a), the robot begins exploration, identifying key frontiers in the current map and computing their corresponding frontier distance costs. The frontier with the lowest distance cost is selected and sent to the local planner to generate a path toward it.  At $t=5$, shown in Fig. \ref{front_imp}(b), the robot continues exploring, and the best key frontier is selected based on the lowest frontier distance cost in the updated map. Notably, frontiers closer to the PointGoal exhibit lower distance costs. Similarly, at $t=15$, in Fig. \ref{front_imp}(c), the selected frontiers are even closer to the PointGoal. Finally, at $t=21$, in Fig. \ref{front_imp}(d), the PointGoal enters the robot’s visible region, allowing the local planner to generate a direct path to the PointGoal.

As the robot explored new areas and revealed key frontiers, ResNets predicted the cost incurred to pass through each key frontier toward the PointGoal. Choosing the minimum frontier distance cost helped the robot to reach the PointGoal. The use of our abstraction along with the frontier distance cost reduced intractability issues and prevented drifting away from the path. The trade-off is that, while the abstraction enhances real-time feasibility, it can occasionally result in conservative frontier choices, potentially overlooking globally optimal but computationally expensive paths. Nevertheless, our empirical results show that this compromise yields significant efficiency gains without compromising navigation performance. 

\begin{figure}[h]
\centering
\includegraphics[width=3.5in]{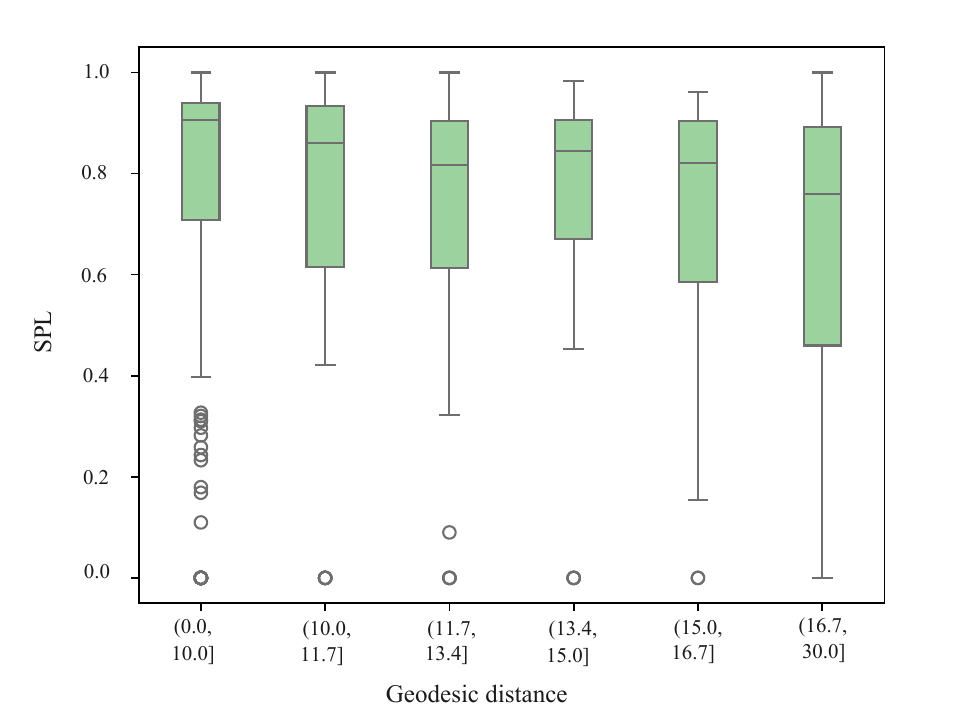}
\caption{Comparison of SPL vs. geodesic distance: The figure illustrates the impact of geodesic distance on SPL values. The proposed model demonstrates strong performance, with longer geodesic distances consistently yielding favorable results.}
\label{splgeo}
\end{figure}

 The average of 32 episodes conducted in each of the 18 environments from the Matterport MP3D's test standard set with an average area of 300  $\textrm{m}^2$  resulted in varying geodesic distances for different starting points and PointGoal for each episode. In Fig. \ref{splgeo}, the geodesic distances of the episodes are categorized into six groups: (0.0, 10.0] m, (10.0, 11.7] m, (11.7, 13.4] m, (13.4, 15.0] m, (15.0, 16.7] m, and (16.7, 30.0] m.

For shorter geodesic distances (0.0, 10.0] m and (10.0, 11.7] m, our model achieved high SPL values, with median scores exceeding 0.9 and a minimum SPL above 0.4, indicating efficient navigation with minimal path deviation. In the mid-range categories (11.7, 13.4] m and (13.4, 15.0] m, SPL scores showed a slight decline due to increased path complexity. However, the model maintained strong performance, with median SPL values around 0.8 and a minimum SPL of approximately 0.3. This gradual decrease suggests that longer geodesic distances introduce more variation in the navigation process.

 \begin{figure}[h]
\centering
\includegraphics[width=3.5in]{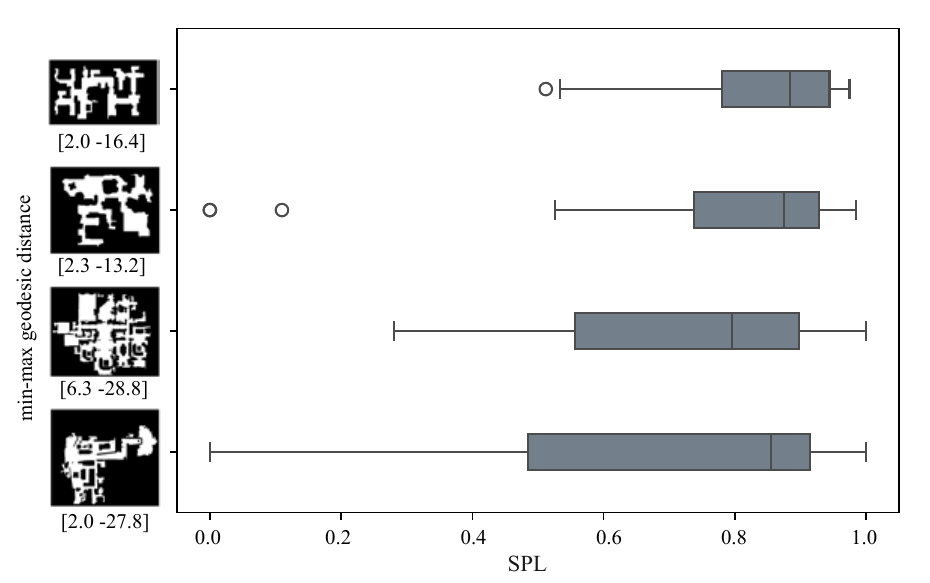}
\caption{Variation of SPL value with geodesic distance in sampled environments: The figure illustrates how the complexity varies with geodesic distance and its corresponding impact on SPL values.}
\label{mapspl}
\end{figure}

For longer geodesic distances (15.0, 16.7] m and (16.7, 30.0] m, SPL values exhibited greater variability, with the minimum SPL dropping to around 0.2 due to increased exploration requirements and suboptimal path selections in complex environments. Despite this, the model consistently maintained a mean SPL above 0.8 across all categories, demonstrating its ability to generalize well to new environments and adapt to increasing navigation challenges.

The impact of geodesic distance on SPL is shown in Fig. \ref{mapspl}, highlighting how SPL values vary across four different environments selected from a set of 18. The first two environments have an area less than 500 $\textrm{m}^2$, while the last two exceed 500 $\textrm{m}^2$. In environments with geodesic distances below 17 m, the model performed well, maintaining minimum SPL scores above 0.5 and median SPL scores above 0.9. However, in more complex environments with geodesic distances over 20 m, the model’s minimum SPL scores ranged from 0 to 0.3. These results highlight the effectiveness of our approach, particularly for shorter and mid-range geodesic distances, while also demonstrating its capability to handle longer paths with reasonable efficiency.

\begin{table*}[h]
\centering\caption{PointGoal navigation model comparisons}\label{pgresult}
\begin{tabular}{lcccccc}

\hline
\multirow{2}{*}{} & \multirow{2}{*}{Models} & \multicolumn{3}{c}{Test-standard} & \multicolumn{2}{c}{ DD-PPO \textless 0.85 SPL} \\
 &  & Success \% & SPL  & SoftSPL   & SPL  & SoftSPL \\ \hline
\multirow{5}{*}{Map-based} & \multicolumn{1}{l}{} & \multicolumn{1}{l}{} & \multicolumn{1}{l}{} & \multicolumn{1}{l}{} \\
 & FBM \cite{97yamauchi}& 70.9 & 0.30 & 0.31 & 0.0 & 0.16\\
 & ANS \cite{20chaplot} & 79.3 & 0.40 & 0.41 &  0.22 & 0.31 \\
 & LAM \cite{22li1}& 88.2 & 0.74 & 0.73 & 0.0 & 0.14\\
 & Proposed CFAM & 90.7 & 0.75 & 0.70 & \bf{0.57} & \bf{0.59}\\ \hline
 \multicolumn{1}{l}{} & \multicolumn{1}{l}{} & \multicolumn{1}{l}{} & \multicolumn{1}{l}{} \\
{Non-map-based} & DD-PPO \cite{20wijmans} & \bf{92.7} & \bf{0.82} & \bf{0.81} & 0.55 & 0.58\\ \hline
\end{tabular}
\end{table*}

Table \ref{pgresult} shows the performance for two testing categories: the test-standard set and the DD-PPO  \textless 0.85 SPL set. The test-standard set displays the average results of 659 episodes across the 18 environments, and the DD-PPO  \textless 0.85 SPL set shows the average results of 167 episodes in which the state-of-the-art DD-PPO model performed poorly, scoring 0.85 SPL or less. 
 \begin{figure}[h]
\centering
\includegraphics[width=3.5in]{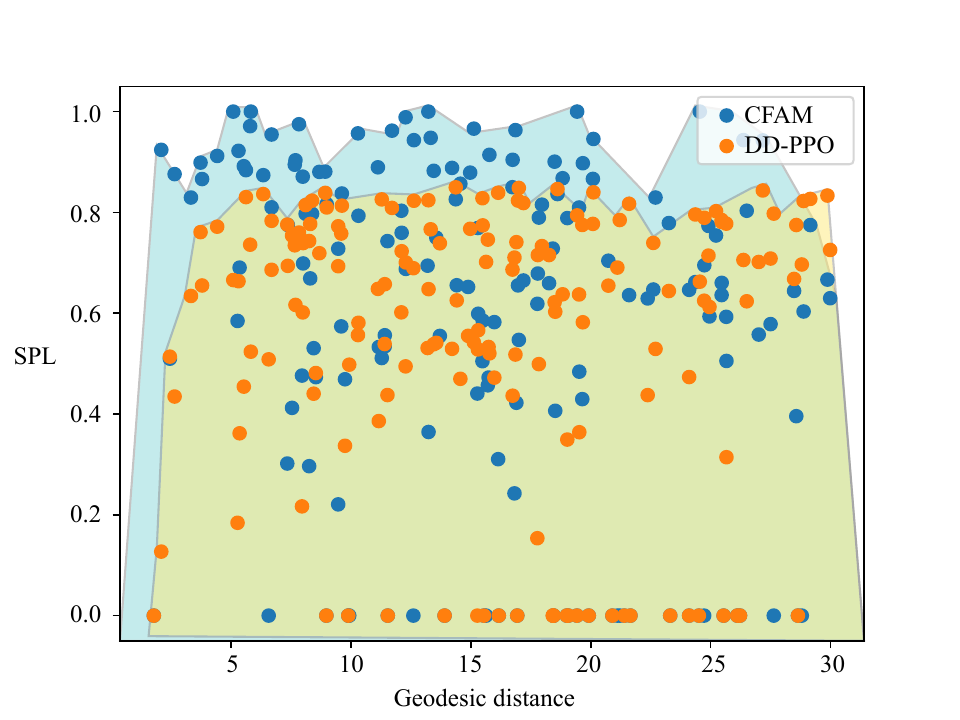}
\caption{Comparison of CFAM and DD-PPO  \textless 0.85 SPL, with CFAM outperforming DD-PPO, showing robustness and adaptability.}
\label{ddppo_cfam}
\end{figure}

From the results, it is evident that our CFAM outperformed the traditional FBM.  FBM's heuristic and greedy selection of key frontiers could lead to the robot getting stuck in unexplorable corners, experiencing longer or indefinite exploration periods, and ultimately resulting in a lower success rate for PointGoal reaching. Since FBM did not follow the shortest path to the PointGoal, low values of SPL and soft SPL were attained. Our model also surpassed the ANS model, a recent end-to-end solution model. The ANS model predicted subgoals on unreachable locations, resulting in a lower success rate. Additionally, the ANS model generated OGM from input data, making the model myopic towards key frontier selection and resulting in longer paths to the PointGoal and lower SPL.  

Furthermore, our model outperformed the baseline LAM model, which relies on multiple transitional probabilities and semantic maps. This reliance can mislead the robot when encountering new environments, leading to the selection of key frontiers with longer paths to the PointGoal and resulting in lower success rates and SPL scores. 

\begin{figure}%
    \centering
    \subfloat[\centering ]{{\includegraphics[width=2.5in]{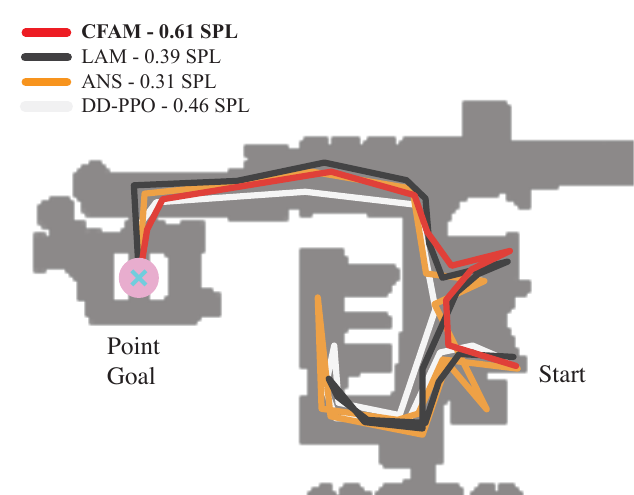} }}%
    \qquad
    \subfloat[\centering ]{{\includegraphics[width=2.5in]{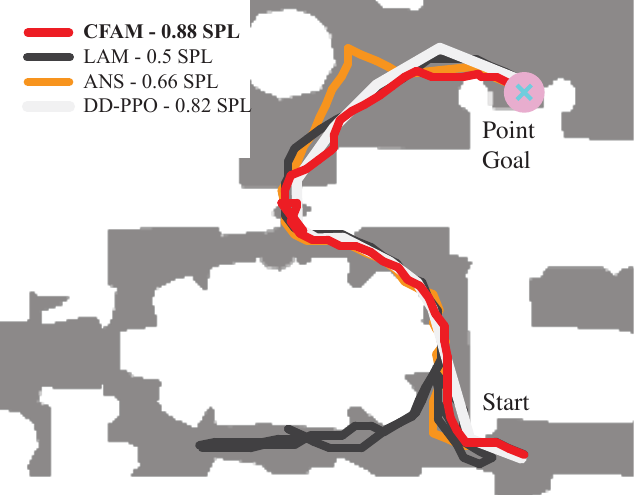} }}%
\qquad
   \subfloat[\centering ]{{\includegraphics[width=2.5in]{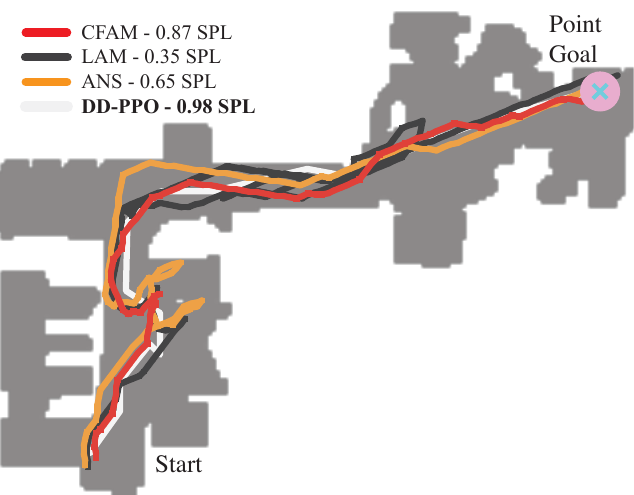} }}%
 \caption{Path covered by baselines and proposed CFAM in environments with (a) 16 m geodesic distance, (b) 10 m geodesic distance, and  (c) 25 m geodesic distance.}%
    \label{allpath}%
\end{figure}

Comparing our model with DD-PPO, our model achieved performance levels close to those of DD-PPO on the test standard set. However, a more detailed analysis from Fig.\ref{ddppo_cfam} reveals that in the DD-PPO \textless 0.85 SPL,  our CFAM exhibited higher SPL and soft SPL values. DD-PPO, as a non-map-based model, relies on short-term, reactive policies using first-person RGB-D input, and often lacks a global spatial understanding.  DD-PPO often failed, particularly in longer geodesic distance maps, by misidentifying nearby but irrelevant rooms as potential subgoal paths to the PointGoal.  In contrast, our CFAM, enhanced by ResNets, initially showed similar behavior,  but quickly discerned the improbability of reaching the PointGoal through these rooms. This is because CFAM utilizes OGMs to maintain a global spatial representation and evaluates frontiers using POMDP-based reasoning, allowing for better long-horizon planning. This capability is illustrated in Fig. \ref{allpath}(a), demonstrating CFAM's resilience in maintaining stable performance even along complex paths.

\begin{figure}[!ht]
\centering
      \subfloat[]{\includegraphics[width=3.5in]{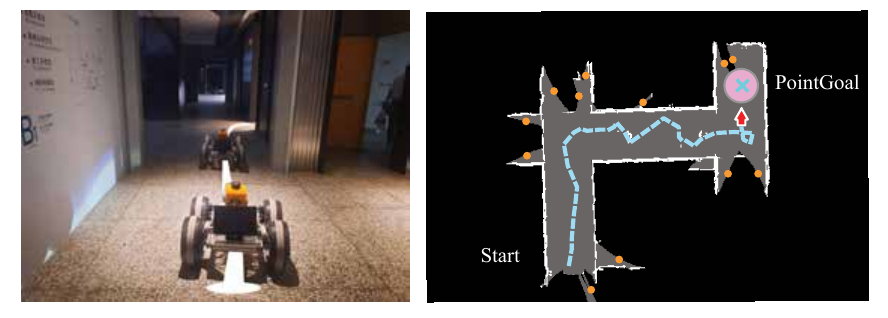}}
\qquad
  \subfloat[]{\includegraphics[width=3.5in]{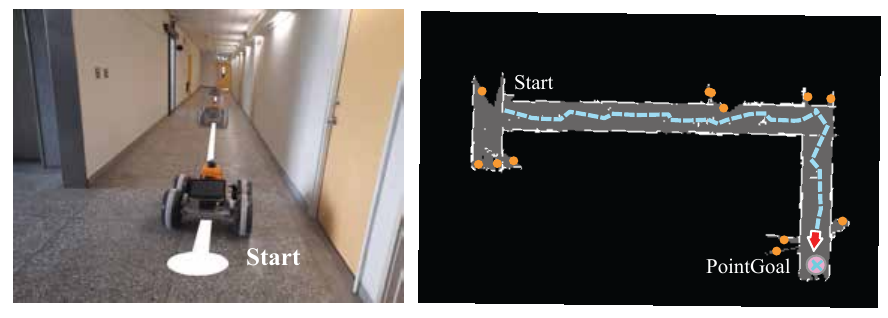}}
\qquad
      \subfloat[]{\includegraphics[width=3.5in]{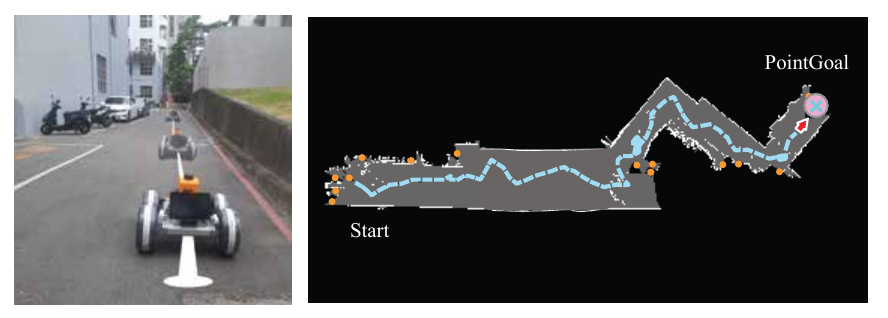}}
\qquad
\caption{Real-world implementation of CFAM in (a) indoor environment on an area of 20 $\textrm{m}^2$, (b) indoor environment on an area of 30 $\textrm{m}^2$, and (c) outdoor environment on an area of 50 $\textrm{m}^2$,  where the robot chooses frontiers and successfully travels to the PointGoal.}
\label{real-world-test}
\end{figure}

Furthermore,  Fig.  \ref{allpath}(b) depicts an environment with an area less than 200 $\textrm{m}^2$, tested at a geodesic distance of 10 m. Fig. \ref{allpath}(c) and \ref{allpath}(a) depict environments greater than 500 $\textrm{m}^2$, tested at geodesic distances of 25 m and 16 m respectively, across all baseline models and our proposed CFAM. In the 10 m geodesic distance environment, our CFAM demonstrated superior performance compared to baselines, following the optimal path. Similarly, in the 25 m geodesic distance environment, the DD-PPO model initially exhibited wandering behavior before correcting its course, whereas our CFAM navigated through the environment, adjusted its path, and successfully reached the PointGoal with a more efficient path than other models. Other models also displayed initial wandering behavior and converged towards the correct path to the PointGoal after covering a certain distance.

In summary, CFAM outperforms DD-PPO in long-range navigation tasks by addressing two core limitations: (1) DD-PPO’s lack of a global map leads to shortsighted decisions and false subgoal selections; (2) its reliance on purely reactive strategies fails in environments requiring long-horizon planning. CFAM overcomes these issues through OGM-based frontier abstraction and POMDP-guided policy decisions, which enable more reliable and efficient goal-reaching behavior, especially in large or complex spaces.

As the geodesic distance and environmental complexity increased, the SPL score gradually decreased, highlighting the model's capability to navigate through challenging environments. The CFAM's ability to achieve higher SPL scores across different categories of geodesic distance demonstrates its proficiency in acquiring the shortest path to the PointGoal. 

Additionally, Fig. \ref{real-world-test} illustrates the robot's performance in real-time testing, where the robot successfully reaches the PointGoal from the start. Fig. \ref{real-world-test}(a) shows the robot traveling indoors, covering an area of 20 $\textrm{m}^2$. At certain instances, the robot deviates from the path but manages to get back on track. Similar behavior is observed in Fig. \ref{real-world-test}(b), also covering an area of 20 $\textrm{m}^2$. In Fig. \ref{real-world-test}(c), the outdoor navigation over an area of 50 $\textrm{m}^2$ shows that the OGM generated consists of higher noise due to outdoor pollutants, creating multiple frontiers to choose from and exhibiting mild wandering behavior. Despite this, the model successfully reaches the destination, demonstrating robustness and adaptability.

Furthermore, domain adaptation was implicitly incorporated through exposure to varying levels of sensor noise, partial observations, occlusions, and spatial ambiguities during training. Rather than relying on explicit domain adaptation techniques, the model leverages domain randomization and sensor-modality-driven augmentation as practical strategies to enhance generalization. During real-world deployments, LIDAR-based OGMs played a crucial role in mitigating the effect of visual occlusions and unstructured clutter, thereby preserving map reliability.

To further validate real-world generalization, tests were conducted across diverse indoor environments—including open-plan rooms and long corridors—as well as semi-structured outdoor spaces. In open spaces, the robot consistently demonstrated efficient navigation with minimal detours, while in long corridors, the model selected key frontiers at appropriate intervals without excessive backtracking. Across all settings, the model exhibited high success rates and strong adaptability, confirming its robustness and generalization capabilities in real-world environments without requiring prior maps.

\section{Conclusion}
This paper introduces a novel model utilizing CFAM for selecting frontiers to guide robots toward their PointGoal.  We address intractability by modifying the belief-based Bellman equation and introducing abstraction. We leverage a modified ResNet18 (ResNets) model trained on synthetic datasets to focus on incomplete maps and calculate frontier distance costs, accounting for longer paths and losing key frontier importance.  The model’s improved performance can be attributed to training on highly diverse synthetic maps, enabling better generalization to unfamiliar indoor environments.  Demonstrated on the Matterport3D dataset using the Habitat simulator, our learning-based path planning approach outperformed LAM by 2.8\%,  ANS by 14.3\%, and FBM by 27.9\% and achieved a success rate of 90.7\% for reaching the PointGoal.  Additionally, our model outperformed the Habitat baseline with a  normalized path length of 3.6\% and soft normalized path length of 1.7\% under certain conditions.  
Beyond simulation, real-world experiments confirm the model’s adaptability across diverse environments, including open spaces, complex environment and long corridors. By leveraging hierarchical control and multi-modal sensor inputs (3D LIDAR, 2D LIDAR, RGB-D), the model effectively handles dynamic obstacles, sensor noise, and occlusions, ensuring robust navigation in complex and unseen settings. The results highlight the potential of POMDP-based navigation in addressing PointGoal navigation challenges, with further advancements possible through enhanced learning strategies and training in larger, more diverse environments to achieve superior generalization. This makes the model a strong candidate for deployment in real-world scenarios such as search-and-rescue, surveillance, and industrial inspection.
However, the abstraction we introduced comes with a trade-off. By limiting how far ahead the model plans, it may miss some frontiers that could lead to better paths in the long run. This makes the model slightly more cautious, focusing on safer, more reliable choices rather than riskier ones with possible high rewards. Still, our results show that this trade-off brings a good balance between speed and success, making the model efficient and reliable overall.  Unlike earlier models, our approach combines hierarchical planning, abstracted belief updates, and synthetic training into a real-time, sensor-agnostic framework. This unification not only improves navigation in complex environments but also sets a foundation for future work on memory efficiency and domain transfer to physical robots.

\bibliographystyle{IEEEtran}
\bibliography{IEEEabrv,mybib}

\end{document}